\documentclass[10pt,twocolumn,letterpaper]{article}
\usepackage[T1]{fontenc}
\usepackage{comment}
\usepackage[pagenumbers]{cvpr} 

\definecolor{cvprblue}{rgb}{0.21,0.49,0.74}
\usepackage[pagebackref,breaklinks,colorlinks,allcolors=cvprblue]{hyperref}
\usepackage{booktabs, multirow, graphicx, amssymb, xcolor}
\newcommand{\cmark}{\textcolor{green!60!black}{$\checkmark$}}
\newcommand{\xmark}{\textcolor{red!80!black}{$\times$}}

\def\confName{CVPR}
\def\confYear{2027}

\title{Seeing Together, Reasoning Apart: Decoupled Key-Value Construction\\
for Training-Free Video Anomaly Detection}

\author{Inpyo Song\\
SungKyunKwan University\\
{\tt\small songinpyo@skku.edu}
\and
Jangwon Lee\\
SungKyunKwan University\\
{\tt\small leejang@skku.edu}
}

\begin{document}
\maketitle

\begin{abstract}
Video anomaly detection (VAD) aims to identify unusual events and determine when they occur. 
Temporal context is often essential, as individual observations may not provide enough information to judge whether an event is anomalous. 
Recent methods use pretrained vision-language models (VLMs) to interpret video events with surrounding context, without task-specific training. 
Yet providing temporal context alone does not determine how information from different moments interacts within the model.
We introduce DeCoVAD, a training-free method that constructs attention keys and values with different temporal dependencies in a frozen VLM. 
This allows the model to draw on broader temporal context while preserving separate representations of the region being scored and its surroundings. 
Experiments on three benchmarks show that DeCoVAD achieves leading frame-level AUROC on UCF-Crime and MSAD. 
It also leads in Macro-AUROC and evaluations with multiple temporal annotations.
By avoiding the overhead of auxiliary pretrained models,
DeCoVAD runs 12.2× faster than the best-performing training-free baseline on MSAD.
\end{abstract}

\suppressfloats[t]
\begin{figure}[t]
\centering
\includegraphics[width=\columnwidth]{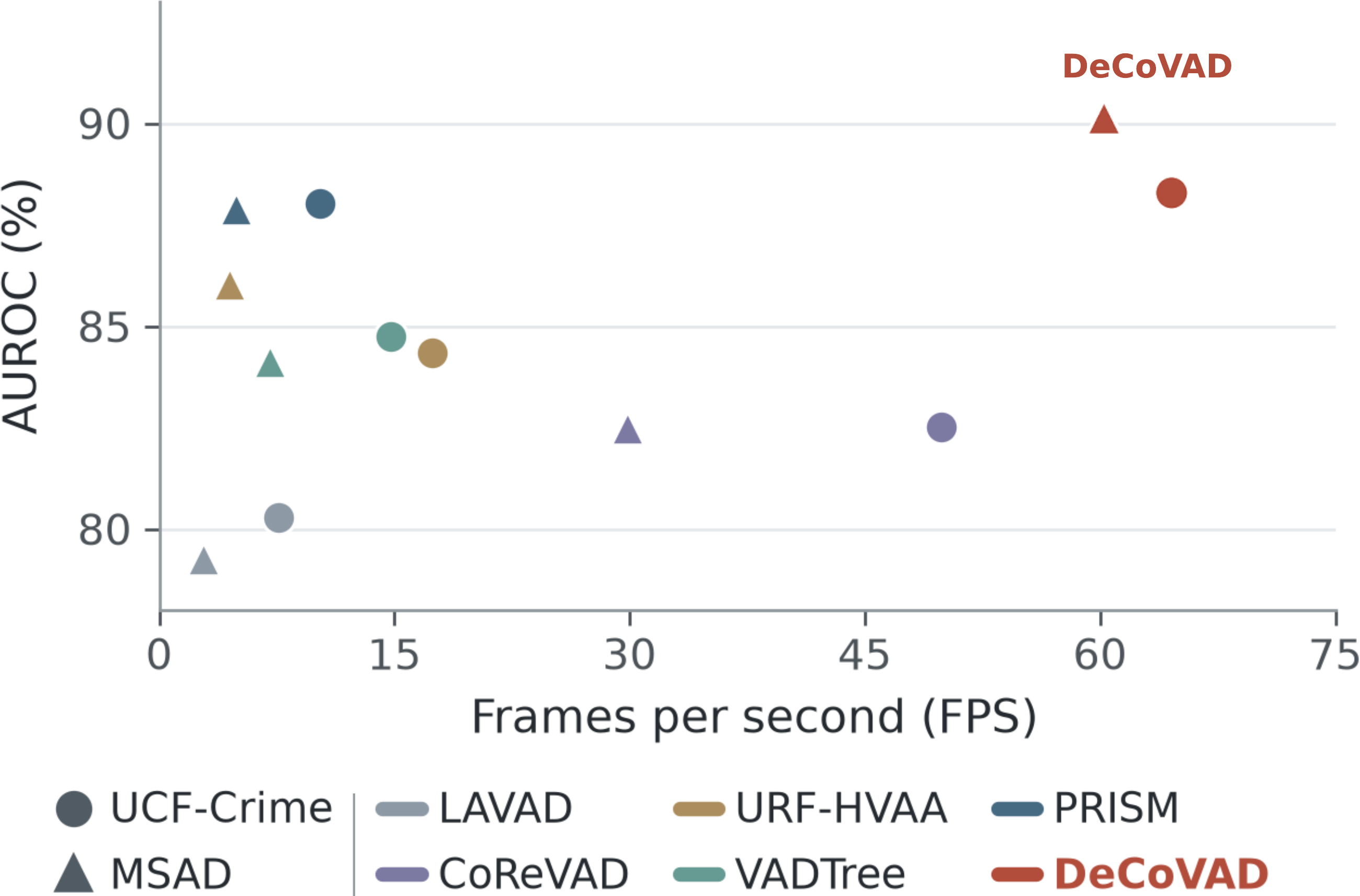}
\caption{
Detection accuracy and processing speed on UCF-Crime and MSAD. 
DeCoVAD achieves the highest frame-level AUROC and fastest processing among the compared training-free methods.
}
\label{fig:accuracy_speed}
\end{figure}

\begin{figure*}[t]
\centering
\includegraphics[width=0.96\linewidth]{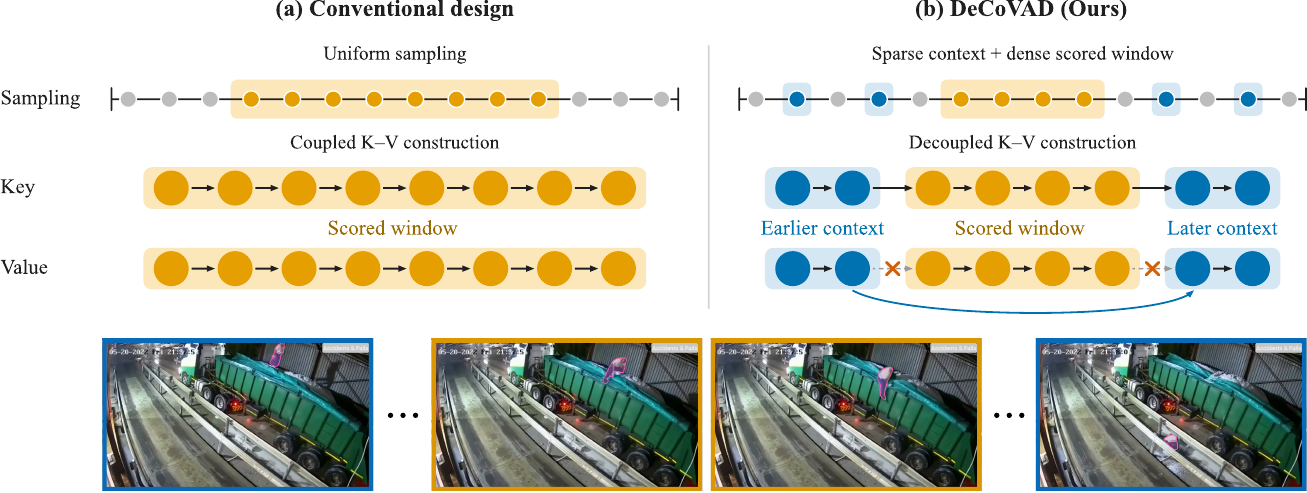}
\caption{
Temporal sampling and decoupled key-value construction. 
(a) Conventional attention constructs keys and values with the same temporal dependencies. 
(b) DeCoVAD retains broader temporal context in keys while constructing values separately for the scored window and its surroundings. 
In the example frames shown below, the scored window alone does not clearly reveal the accident. 
Earlier context shows a person on top of the cargo, while later context shows the person lying below, suggesting a fall.
}
\label{fig:concept}
\end{figure*}

\section{Introduction}
\label{sec:introduction}

Video anomaly detection (VAD) aims to identify unusual or dangerous
events, such as accidents and violence, and determine when they
occur~\cite{sultani2018real,wu2020not,zhu2024advancing,song2025anomaly,song2025real}.
VAD methods typically assign anomaly scores over time to distinguish
these events from normal activity. However, scores computed from
individual observations may not capture the broader temporal context
needed to interpret them. As a result, an observation may be ambiguous
when considered alone. Temporal context can help resolve this ambiguity
by revealing how events unfold and relate to one another
~\cite{zanella2024harnessing,li2026vadtree}.

Recent VAD methods use pretrained vision-language models (VLMs) to
interpret video evidence in a training-free manner, without
task-specific parameter updates. They process video information through
temporal summaries, event hierarchies, and score refinement to produce
anomaly scores~\cite{zanella2024harnessing,li2026vadtree,chenprism}.
These approaches determine what temporal evidence is available for a judgment.
However, it is also important to consider how the VLM encodes surrounding context
in relation to the information within the interval being scored.
In particular, anomaly scoring requires the model to use surrounding context
while making a judgment specific to that interval.

Surrounding context can clarify events that are ambiguous within the
scored window alone. For example, the frames at the bottom of
Figure~\ref{fig:concept} illustrate how earlier and later context can
help identify a fall. This suggests distinct roles for the scored
window and its context: the former is the target of the judgment, while
the latter provides information for interpreting it. Within a VLM,
attention relates information through keys (K), which guide a query's
selection of information, and values (V), which supply the content
combined using that selection~\cite{vaswani2017attention}.

Standard causal attention derives both keys and values from the same
hidden states, so they inherit the same temporal dependencies
(Figure~\ref{fig:concept}(a)).
In contrast, we retain cross-group dependencies in keys, allowing
attention weights to reflect relationships between the scored window
and its surrounding context.
For values, however, we construct representations separately for the
scored window and the surrounding context.

To this end, we introduce DeCoVAD (Decoupled Key-Value Construction for Video Anomaly Detection),
which decouples the temporal dependencies used to construct keys and
values within a frozen VLM (Figure~\ref{fig:concept}(b)).
It samples frames densely from the window being scored and sparsely from its earlier and later context.
Full K retains dependencies across both frame groups, whereas Partitioned V is constructed separately
for the scored window and the surrounding context.
The resulting detector operates entirely within a single frozen VLM, without auxiliary pretrained models.

DeCoVAD achieves the highest frame-level AUROC among the compared
training-free methods on UCF-Crime and MSAD while substantially reducing
processing time (Figure~\ref{fig:accuracy_speed}). On MSAD, it improves
AUROC over PRISM~\cite{chenprism} by 2.27 percentage points and processes
videos $12.2\times$ faster. The gains extend to distinguishing anomalous
events from normal activity within individual videos
~\cite{song2026look} and persist under multiple temporal annotations
~\cite{liu2025rethinking}.
Together, these results demonstrate the effectiveness and efficiency of decoupled key-value construction
for training-free VAD with a single frozen VLM.

Our main contributions are:
\begin{itemize}[leftmargin=*,itemsep=2pt,topsep=0pt]
    \item We introduce decoupled key-value construction for
    training-free VAD, combining cross-group dependencies in keys with
    separate value construction for the scored window and context.
    \item We develop an efficient pipeline that combines sparse context
    and a dense scored window with direct anomaly scoring in a single
    frozen VLM.
    \item We report leading detection and within-video ranking
    performance on UCF-Crime and MSAD, faster inference, and consistent
    gains under multiple temporal annotations.
\end{itemize}

\section{Related Work}
\label{sec:related_work}

\subsection{Video Anomaly Detection}

Methods trained only on normal videos detect anomalies as
deviations from learned patterns of appearance and
motion~\cite{hasan2016learning,liu2018future,park2020learning,wang2022jigsaw,song2026bounding}.
Weakly supervised approaches use video-level labels to learn
frame-level anomaly scores~\cite{sultani2018real,tian2021weakly,zhong2019graph,zhang2023completeness}.
More recently, pretrained vision-language models have been adapted
for weakly supervised VAD~\cite{wu2024vadclip,wu2024weakly} and
open-vocabulary anomaly recognition~\cite{wu2024openvocabulary,li2025anomize}.
The use of language has also prompted studies of whether detectors
follow specified anomaly definitions~\cite{song2026rethinking} and
whether their explanations are grounded in visual
evidence~\cite{song2026instance}.

Training-free approaches use pretrained models to assess anomalous
events without task-specific parameter
updates~\cite{zanella2024harnessing,lin2026unified,li2026vadtree,chenprism}.
Textual descriptions and event representations organize visual evidence
for anomaly scoring~\cite{zanella2024harnessing,li2026vadtree}, while
normal reference frames can provide rules for judging subsequent
observations~\cite{yang2025follow}.
These pipelines can combine multiple pretrained models for captioning,
event segmentation, and score
refinement~\cite{zanella2024harnessing,li2026vadtree}.
DeCoVAD instead computes anomaly scores directly within a single frozen VLM.
It modifies temporal dependencies in the VLM's key and value
representations, without auxiliary pretrained models.

\begin{figure*}[t]
\centering
\includegraphics[width=\textwidth]{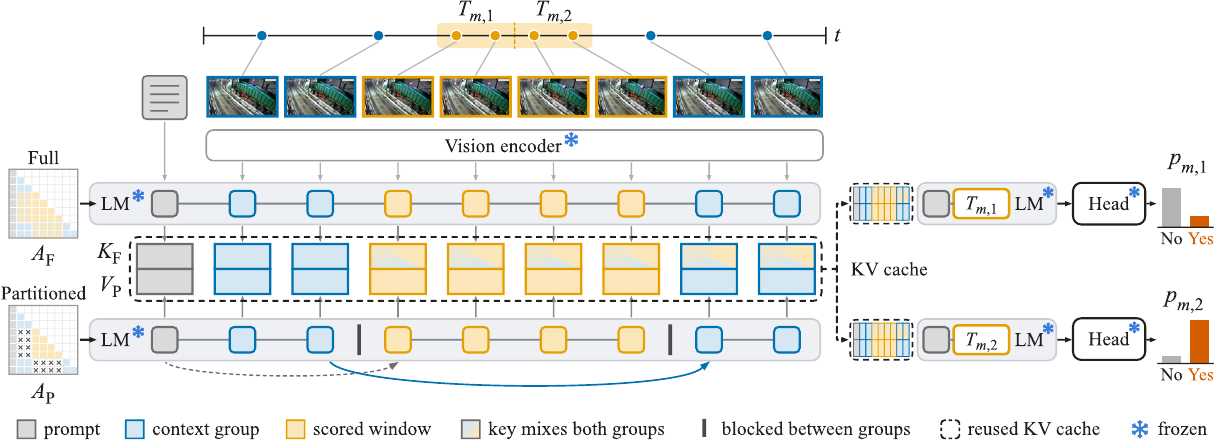}
\caption{
DeCoVAD pipeline.
Shared visual features are used to construct the Full and Partitioned Prefixes in a frozen VLM.
Full K and Partitioned V form a combined KV cache. 
DeCoVAD reuses this cache across target questions and uses Yes/No answer probabilities as anomaly scores.
}
\label{fig:method}
\end{figure*}

\subsection{KV Caching and Key-Value Construction}

Judging multiple intervals in a video may require repeatedly
encoding the same temporal context.
Video encoders capture temporal relationships in learned
features~\cite{feichtenhofer2019slowfast,wang2018non,bertasius2021spacetime},
while VLM-based VAD organizes context through summaries and related
segments~\cite{zanella2024harnessing,ye2025vera,li2026vadtree}.
In LLM inference, KV cache sharing and reuse reduce repeated
context processing~\cite{kwon2023efficient,gim2024promptcache}.
For multiple text passages, independent encoding enables their
cached states to be reused, with attention adaptation or selective
recomputation used to combine them~\cite{yang2025ape,10.1145/3689031.3696098}.
DeCoVAD similarly reuses a video prefix across target questions
to avoid repeated context encoding.

Beyond cache reuse, prior work modifies key-value construction
through mixing across token positions or value reuse across
layers~\cite{xu2025kv,zhou2025value}.
These approaches train modified language models to improve induction
or information propagation across layers.
DeCoVAD instead constructs keys and values with different
temporal dependencies for anomaly scoring.
Full K retains cross-group dependencies, whereas Partitioned V
is constructed separately for the scored window and its context.
This construction adapts context processing within a frozen VLM,
without additional parameter training.

\section{Method}
\label{sec:method}

Given a video, DeCoVAD produces an anomaly score for each original frame.
It first samples frames from a scored window and its surrounding context,
then constructs Full K and Partitioned V from their shared visual features.
Questions about target intervals within the window produce interval scores.
We average overlapping predictions to obtain frame scores.
Figure~\ref{fig:method} shows this process.
We use Qwen3-VL-8B-Instruct~\cite{bai2025qwen3} keeping frozen.

\subsection{Sparse Context and Dense Scored Window}
\label{sec:temporal_input}

Each observation contains a densely sampled scored window and sparsely
sampled earlier and later context (Figure~\ref{fig:concept}).
The scored window contains two target intervals, each evaluated by a
separate question.
Both intervals share the scored-window group.
Earlier and later context together form the context group.

Within each video, let $M$ be the number of scored windows.
We index them by start time and write $W_m$ for window
$m\in\{1,\ldots,M\}$.
We use eight-second windows with a four-second stride.
The last scored window ends with the video.
A video shorter than eight seconds forms one scored window of its actual duration.
The observation interval spans up to 32 seconds, is centered on $W_m$,
and is clipped to the video boundaries.
Frames before and after $W_m$ provide earlier and later context,
respectively.

Each $W_m$ is split into two equal target intervals $T_{m,r}$,
where $r\in\{1,2\}$ indexes the first and second halves.
Each target interval is four seconds long for an eight-second window.
Window and target boundaries are measured in seconds from the video start.
Intervals include their start and exclude their end.

We allocate 16 of the 32 input frames to the scored window and 16 to context.
Frames within $W_m$ are sampled uniformly.
Context frames are sampled uniformly from the observation interval
outside $W_m$ on each available side.
This allocation gives the scored window detailed coverage while extending the temporal context.
We split the context frames equally between earlier and later context when both are available, and use one side when necessary.
If there is no context outside the scored window, all 32 frames come from the scored window.

We order the sampled frames chronologically.
The backbone represents consecutive frame pairs as video units.
Each unit receives the mean frame timestamp relative to the observation
start, and both frames belong to the same frame group.
Both target questions use these observed frames.

\subsection{Decoupled Key-Value Construction}
\label{sec:prefixes}
\label{sec:kv_composition}

DeCoVAD uses cross-group context for attention matching while constructing
values separately for the scored window and context group.
We obtain the keys from the Full Prefix and the values from the
Partitioned Prefix.

A prefix contains the video tokens and accompanying text that precede the anomaly definition and target question.
For each scored window, we encode the same prefix in two ways.
Both encodings share visual features computed once by the vision encoder,
as well as the same timestamps.
They differ in which frame groups can interact during prefix construction.

The Full Prefix uses standard causal attention across the observed frames.
The Partitioned Prefix restricts causal attention to tokens in the same frame group and to common prompt tokens.
Earlier and later context belong to the same group, so later context tokens can use earlier context.
The scored window remains a separate group.
We use the subscripts $F$ and $P$ for the Full and Partitioned Prefixes.

For a prefix with $n$ tokens, let $i,j\in\{1,\ldots,n\}$ index token positions.
Let $g(i)\in\{\mathrm{common},\mathrm{window},\mathrm{context}\}$ denote the group of token $i$.
The window group contains the scored window, and the context group contains both earlier and later context.
Visual tokens, timestamps, and boundary markers inherit their video unit's group.
Prompt tokens shared by both groups are assigned to the common group.

The binary mask $A_P(i,j)$ equals one when token $i$ can attend to
token $j$, and zero otherwise.
Using $\mathbb{1}[\cdot]$ to denote one for a true condition and zero
for a false condition, we define
\begin{equation}
\begin{aligned}
A_P(i,j)
&=\mathbb{1}[j \leq i] \\
&\quad\cdot\mathbb{1}\!\left[g(i)=g(j)\ \lor\ g(j)=\mathrm{common}\right].
\end{aligned}
\label{eq:partition_mask}
\end{equation}
The first factor enforces causal order.
The second permits access to the same frame group and to common tokens.
The mask preserves causal attention within each frame group and blocks
attention between the two frame groups.

Partitioning changes language-model dependencies while retaining the shared
visual features, token order, and positional coordinates.
Each position identifies the same input token in both prefixes.

For a fixed scored window, language-model layer, and KV head, let
$K_{F,i}$ be the Full Prefix key vector at token position $i$, and
$V_{P,i}$ the corresponding Partitioned Prefix value vector.
We construct the combined prefix KV cache by pairing $K_{F,i}$ with
$V_{P,i}$ at each token position, layer, and KV head.
When a target question reads the prefix, its queries compute attention
weights against Full K and use those weights to combine Partitioned V.
The question retains the model's original attention pattern and can read
both frame groups.

\subsection{Scoring Target Intervals}
\label{sec:anomaly_scoring}

For each target interval $T_{m,r}$, we start from the same combined
prefix KV cache and append the fixed anomaly definition followed by
a question specifying the interval boundaries.
The definition treats unusual harmful actions and ongoing dangerous states as anomalies.
The question asks whether such an event is visible within the target interval.
It can attend to all observed frames, including the other half of the scored window and both earlier and later context.
The question expresses the boundaries relative to the observation start,
using the same time origin as the input timestamps.
Supplementary Section~\ref{sec:scoring_prompt} gives the fixed definition and question template.

Yes and No are each represented by one token.
Let $\lambda^{\mathrm{Yes}}_{m,r}$ and $\lambda^{\mathrm{No}}_{m,r}$
denote their next-token log probabilities after the question for $T_{m,r}$.
The model's original output head provides these probabilities.
Normalizing over the two answer tokens gives the interval anomaly
score $p_{m,r}\in[0,1]$:
\begin{equation}
p_{m,r}
=
\frac{\exp(\lambda^{\mathrm{Yes}}_{m,r})}
     {\exp(\lambda^{\mathrm{Yes}}_{m,r})
      +\exp(\lambda^{\mathrm{No}}_{m,r})}\,.
\label{eq:interval_score}
\end{equation}
This computes a score directly without generating an answer
sentence~\cite{song2026vlm}.

Sliding scored windows produce overlapping interval predictions.
Let $t$ be an original video frame's timestamp in seconds from the video start.
The set $\mathcal{J}(t)=\{(m,r)\mid t\in T_{m,r}\}$ contains the
indices of the target intervals that cover that frame.
Every frame is covered by at least one interval.
We average their scores to obtain the raw frame score $s(t)$:
\begin{equation}
s(t)
=
\frac{1}{|\mathcal{J}(t)|}
\sum_{(m,r)\in\mathcal{J}(t)}p_{m,r}
\label{eq:frame_score}
\end{equation}
where $|\mathcal{J}(t)|$ is the number of target intervals covering the frame.

\begin{table*}[!t]
\centering
\caption{Frame-level detection (\%).
$\dagger$ marks baseline metrics computed for this comparison.
MSAD $N$ gives the test video count.
Bold and underlining indicate the best and second-best detection scores
in the lower group.}
\label{tab:vad_comparison}
\small
\setlength{\tabcolsep}{3pt}
\renewcommand{\arraystretch}{1.06}
\begin{tabular}{@{}lccrrrrcrr@{}}
\toprule
\multirow{2}{*}{Method}
& \multirow{2}{*}{\shortstack{Zero-shot}}
& \multirow{2}{*}{\shortstack{Training-free}}
& \multicolumn{2}{c}{UCF-Crime}
& \multicolumn{2}{c}{XD-Violence}
& \multicolumn{3}{c}{MSAD} \\
\cmidrule(lr){4-5}\cmidrule(lr){6-7}\cmidrule(l){8-10}
& & & AUROC & AP & AUROC & AP & $N$ & AUROC & AP \\
\midrule
\multicolumn{10}{@{}l}{\textit{Reported results}} \\
\citet{sultani2018real}
& \xmark & \xmark & 77.92 & -- & -- & 73.20 & -- & -- & -- \\
GODS~\cite{wang2019gods}
& \xmark & \xmark & 70.46 & -- & 61.56 & -- & -- & -- & -- \\
RTFM~\cite{tian2021weakly}
& \xmark & \xmark & 83.31 & -- & -- & 77.81 & 240 & 86.70 & 66.30 \\
CLIP-TSA~\cite{joo2023clip}
& \xmark & \xmark & 87.58 & -- & -- & 82.19 & -- & -- & -- \\
MGFN~\cite{chen2023january}
& \xmark & \xmark & 86.98 & -- & -- & 80.11 & 240 & 85.00 & 63.50 \\
FDPN~\cite{song2025anomaly}
& \xmark & \xmark & 88.03 & -- & -- & -- & -- & -- & -- \\
STPrompt~\cite{wu2024weakly}
& \xmark & \xmark & 88.08 & -- & -- & -- & -- & -- & -- \\
Holmes-VAU~\cite{zhang2025holmes}
& \xmark & \xmark & 88.96 & -- & -- & 87.68 & -- & -- & -- \\
VERA~\cite{ye2025vera}
& \xmark & \cmark & 86.55 & -- & 88.26 & 70.54 & -- & -- & -- \\
UR-DMU (ZS)~\cite{zhou2023dual,lin2026unified}
& \cmark & \cmark & -- & -- & -- & -- & 360 & 74.30 & 53.40 \\
CLIP~\cite{radford2021learning}
& \cmark & \cmark & 53.16 & -- & 38.21 & 17.83 & -- & -- & -- \\
LLaVA-1.5~\cite{liu2024improved}
& \cmark & \cmark & 72.84 & -- & 79.62 & 50.26 & -- & -- & -- \\
LAVAD~\cite{zanella2024harnessing}
& \cmark & \cmark & 80.28 & -- & 85.36 & 62.01 & -- & -- & -- \\
CoReVAD~\cite{lim2026corevad}
& \cmark & \cmark & 82.51 & -- & 91.44 & 70.94 & -- & -- & -- \\
URF-HVAA (fixed)~\cite{lin2026unified}
& \cmark & \cmark & 84.28 & -- & 91.34 & 68.07 & 360 & 85.90 & 76.40 \\
URF-HVAA (adaptive)~\cite{lin2026unified}
& \cmark & \cmark & 84.08 & -- & 91.23 & 68.03 & 360 & 86.00 & 75.90 \\
EventVAD~\cite{shao2025eventvad}
& \cmark & \cmark & 82.03 & -- & 87.51 & 64.04 & -- & -- & -- \\
VADTree~\cite{li2026vadtree}
& \cmark & \cmark & 84.74 & -- & 90.44 & 67.82 & 240 & 89.32 & 71.41 \\
Prob-VAD~\cite{song2026vlm}
& \cmark & \cmark & 85.26 & 40.87 & 91.40 & 70.25 & -- & -- & -- \\
PRISM~\cite{chenprism}
& \cmark & \cmark & 88.85 & -- & 93.42 & 77.48 & 240 & 91.84 & 75.48 \\
\midrule
\multicolumn{10}{@{}l}{\textit{Reproduced results}} \\
LAVAD$^\dagger$~\cite{zanella2024harnessing}
& \cmark & \cmark & 80.29 & 27.17 & 85.37 & 61.92 & 360 & 79.26 & 65.22 \\
CoReVAD$^\dagger$~\cite{lim2026corevad}
& \cmark & \cmark & 82.51 & 25.57 & 91.44 & 70.94 & 360 & 82.50 & 66.20 \\
URF-HVAA$^\dagger$~\cite{lin2026unified}
& \cmark & \cmark & 84.36 & 36.13 & 91.33 & 67.95 & 360 & 86.04 & 76.53 \\
VADTree$^\dagger$~\cite{li2026vadtree}
& \cmark & \cmark & 84.75 & \underline{42.06} & 90.46 & 67.83 & 360 & 84.14 & 73.28 \\
PRISM$^\dagger$~\cite{chenprism}
& \cmark & \cmark & \underline{88.01} & 35.28 & \textbf{93.12} & \textbf{76.18} & 360 & \underline{87.89} & \underline{78.69} \\
DeCoVAD
& \cmark & \cmark & \textbf{88.30} & \textbf{46.15} & \underline{91.59} & \underline{75.64} & 360 & \textbf{90.15} & \textbf{82.40} \\
\bottomrule
\end{tabular}
\end{table*}

\section{Experimental Results}
\label{sec:experimental_results}

\subsection{Experimental Setup}
\label{sec:experimental_setup}

\paragraph{Datasets.}
We evaluate on the 290 test videos of UCF-Crime~\cite{sultani2018real},
the 800 test videos of XD-Violence~\cite{wu2020not}, and the
360 test videos of MSAD Protocol~(i)~\cite{zhu2024advancing}.
The MSAD test set contains 120 normal and 240 anomalous videos.

\paragraph{Overall detection.}
We compute frame-level area under the receiver operating characteristic
curve (AUROC) and average precision (AP) by pooling scores and binary
annotations over all original frames in each test set.
AUROC is the primary metric for UCF-Crime and MSAD.
AP is the primary metric for XD-Violence.
We report all detection metrics as percentages.
Metrics and their differences are computed before rounding.

\paragraph{Multiple annotations.}
Prob-AUC and Prob-AP evaluate predictions against the multiple
temporal annotations released by \citet{liu2025rethinking}.
Each frame receives a soft label equal to the mean of its four
binary annotations.
At each score threshold, predicted positive frames contribute their
soft labels to true positives and the complementary weights to
false positives.
Prob-AUC and Prob-AP normalize the resulting ROC and precision-recall
curve areas between their worst and best possible values for those
soft labels.
We use the official metric implementation on UCF290, UCF251, and
MSAD-WS240.
UCF251 is the authors' evaluation subset, which excludes the 39 videos
in Burglary, Shoplifting, and Stealing from UCF290.
MSAD-WS240 is the reannotated Protocol~(ii) test set with 120 normal
and 120 anomalous videos.

\paragraph{Within-video ranking.}
Within-AUROC and Macro-AUROC measure how well anomaly scores
distinguish anomalous from normal frames within the same
video~\cite{song2026look}.
Both metrics use videos that contain anomalous and normal frames.
For video $v$, let $P_v$ and $N_v$ denote its numbers of anomalous
and normal frames.
Within-AUROC averages per-video AUROC with weight $P_vN_v$.
This is equivalent to comparing every anomalous frame with every
normal frame in the same video, with tied pairs receiving half credit.
Macro-AUROC instead gives equal weight to each video's AUROC.

\begin{table*}[t]
\centering
\caption{Detection with four temporal annotations per video (\%).
MSAD-WS240 uses Protocol~(ii).
Bold and underlining indicate the best and second-best scores.}
\label{tab:multiple_annotations}
\small
\setlength{\tabcolsep}{10pt}
\renewcommand{\arraystretch}{1.08}
\begin{tabular}{@{}lrrrrrr@{}}
\toprule
\multirow{2}{*}{Method}
& \multicolumn{2}{c}{UCF290}
& \multicolumn{2}{c}{UCF251}
& \multicolumn{2}{c}{MSAD-WS240} \\
\cmidrule(lr){2-3}\cmidrule(lr){4-5}\cmidrule(l){6-7}
& Prob-AUC & Prob-AP & Prob-AUC & Prob-AP & Prob-AUC & Prob-AP \\
\midrule
LAVAD$^\dagger$ & 78.90 & 34.19 & 84.72 & 44.54 & 87.28 & 54.26 \\
CoReVAD$^\dagger$ & 84.02 & 39.11 & 88.39 & 43.69 & 88.72 & 55.91 \\
URF-HVAA$^\dagger$ & 83.26 & 44.63 & 89.21 & 48.96 & \underline{91.21} & \underline{67.39} \\
VADTree$^\dagger$ & 85.16 & 52.22 & 89.53 & \underline{55.45} & 89.42 & 60.78 \\
PRISM$^\dagger$ & \underline{88.85} & \underline{52.40} & \underline{91.97} & 55.11 & 90.60 & 65.54 \\
\midrule
DeCoVAD & \textbf{90.44} & \textbf{65.31} & \textbf{92.95} & \textbf{69.83} & \textbf{92.92} & \textbf{73.81} \\
\bottomrule
\end{tabular}
\end{table*}

\begin{table}[t]
\centering
\caption{Within-video ranking (\%).
Within and Macro denote Within-AUROC and Macro-AUROC.
Bold and underlining indicate the best and second-best scores.}
\label{tab:within_video}
\small
\setlength{\tabcolsep}{2pt}
\renewcommand{\arraystretch}{1.08}
\begin{tabular*}{\columnwidth}{@{\extracolsep{\fill}}lrrrrrr@{}}
\toprule
\multirow{2}{*}{Method}
& \multicolumn{2}{c}{UCF-Crime}
& \multicolumn{2}{c}{XD-Violence}
& \multicolumn{2}{c}{MSAD} \\
\cmidrule(lr){2-3}\cmidrule(lr){4-5}\cmidrule(l){6-7}
& Within & Macro & Within & Macro & Within & Macro \\
\midrule
LAVAD$^\dagger$ & 61.68 & 57.88 & 64.79 & 59.50 & 64.64 & 53.53 \\
CoReVAD$^\dagger$ & 72.17 & 68.55 & 77.72 & 72.93 & 70.66 & \underline{74.96} \\
URF-HVAA$^\dagger$ & 68.71 & 72.49 & 83.76 & \underline{76.05} & 76.46 & 63.20 \\
VADTree$^\dagger$ & \underline{74.19} & 63.66 & 80.79 & 73.36 & 74.27 & 66.90 \\
PRISM$^\dagger$ & 73.13 & \underline{75.38} & \textbf{86.38} & 72.85 & \underline{86.27} & 68.90 \\
\midrule
DeCoVAD & \textbf{77.70} & \textbf{79.49} & \underline{86.15} & \textbf{79.51} & \textbf{90.92} & \textbf{77.78} \\
\bottomrule
\end{tabular*}
\end{table}

\paragraph{Comparison protocol.}
Table~\ref{tab:vad_comparison} separates results reported by prior
papers from evaluation on common test sets.
We compute all comparison metrics on the same test sets and annotations,
using released predictions where available and otherwise running the official pipelines.
For CoReVAD on UCF-Crime and XD-Violence, we reuse released
responses and apply the official scoring pipeline.
For MSAD, we use the UCF-Crime configurations of LAVAD and CoReVAD.
We mark these baseline results with $\dagger$ and retain each
baseline's final postprocessing throughout the comparisons.
A dash in a detection column indicates an unavailable result.

\paragraph{Implementation details.}
DeCoVAD uses the frozen Qwen3-VL-8B-Instruct
backbone~\cite{bai2025qwen3} with no VAD parameter updates.
We use the temporal sampling and target intervals from
Section~\ref{sec:temporal_input}, with RGB frames resized to $448\times448$.
Our variants use the same anomaly definition and target questions.
We average overlapping interval predictions at the original frame timestamps.
We apply the same temporal smoothing to frame scores on all three datasets.

\subsection{Comparison with Existing Methods}
\label{sec:main_results}

\paragraph{Overall detection.}
DeCoVAD leads the comparison in AUROC and AP on UCF-Crime and MSAD
using a single frozen VLM
(Table~\ref{tab:vad_comparison}).
AUROC reaches 88.30\% on UCF-Crime and 90.15\% on MSAD,
with a gain of 2.27 percentage points over PRISM on MSAD.
On XD-Violence, DeCoVAD obtains 75.64\% AP, close to PRISM's
76.18\%, and 91.59\% AUROC.
These results show that modifying information processing within the VLM
can provide competitive detection without auxiliary pretrained models.

\paragraph{Multiple annotations.}
The temporal extent of an event can remain ambiguous even when
annotators agree that the event occurred.
DeCoVAD achieves the highest Prob-AUC and Prob-AP on UCF290,
UCF251, and MSAD-WS240 (Table~\ref{tab:multiple_annotations}).
On UCF290, it exceeds PRISM by 1.59 percentage points in Prob-AUC
and 12.92 points in Prob-AP.
The consistent advantage across these evaluation sets shows that
the detection gains also hold when the reference labels reflect
variation among annotators.

\paragraph{Within-video ranking.}
Within-video comparisons examine whether the scores distinguish
anomalous events from normal activity in the same video
(Table~\ref{tab:within_video}).
DeCoVAD improves Within-AUROC over the strongest baseline by
3.51 percentage points on UCF-Crime and 4.65 points on MSAD.
The gains therefore extend to distinguishing anomalous events from
the normal activity that surrounds them within a video.
DeCoVAD also achieves the highest Macro-AUROC on all three datasets,
so its advantage holds when each video's AUROC receives equal weight.

XD-Violence shows a different pattern across the evaluation metrics.
DeCoVAD's pooled AUROC is lower than PRISM's 93.12\%, yet their
Within-AUROC scores are close at 86.15\% and 86.38\%, respectively.
DeCoVAD reaches 79.51\% Macro-AUROC,
exceeding the strongest baseline, URF-HVAA, by 3.46 percentage points.
Thus, the lower pooled result coexists with stronger average
discrimination within individual videos.
The change in ranking from Within-AUROC to Macro-AUROC also shows
that relative performance depends on the weight assigned to each video.
Pooled evaluation also compares scores across videos and includes
entirely normal videos, which the within-video metrics omit.
Differences in score levels across videos may therefore contribute
to the remaining gap on XD-Violence.

\begin{table*}[t]
\centering
\caption{Processing time and computation on six videos per dataset.
Both timing metrics include decoding (mean $\pm$ SD over three repetitions).
TFLOPs are averaged per video.
$\dagger$ marks our baseline measurements.
Lower is better.}
\label{tab:external_cost}
\small
\setlength{\tabcolsep}{4pt}
\renewcommand{\arraystretch}{1.08}
\begin{tabular*}{\textwidth}{@{\extracolsep{\fill}}lrrrrrr@{}}
\toprule
\multirow{2}{*}{Method}
& \multicolumn{3}{c}{UCF-Crime}
& \multicolumn{3}{c}{MSAD} \\
\cmidrule(lr){2-4}\cmidrule(l){5-7}
& Time (s/video) & Time / duration & TFLOPs
& Time (s/video) & Time / duration & TFLOPs \\
\midrule
LAVAD$^\dagger$ & $309.079\pm1.328$ & $3.937\pm0.017$ & 18,443 & $219.937\pm28.478$ & $10.707\pm1.386$ & 4,820 \\
CoReVAD$^\dagger$ & $47.229\pm0.071$ & $0.602\pm0.001$ & 3,542 & $20.645\pm0.127$ & $1.005\pm0.006$ & 933 \\
URF-HVAA$^\dagger$ & $135.444\pm1.315$ & $1.725\pm0.017$ & 3,407 & $137.450\pm34.864$ & $6.691\pm1.697$ & 8,353 \\
VADTree$^\dagger$ & $159.811\pm1.654$ & $2.036\pm0.021$ & 5,415 & $87.287\pm0.966$ & $4.249\pm0.047$ & 2,282 \\
PRISM$^\dagger$ & $229.299\pm0.666$ & $2.921\pm0.008$ & 4,570 & $124.808\pm1.897$ & $6.076\pm0.092$ & 1,775 \\
\midrule
DeCoVAD & $\mathbf{36.507}\pm\mathbf{0.067}$ & $\mathbf{0.465}\pm\mathbf{0.001}$ & \textbf{2,252}
& $\mathbf{10.217}\pm\mathbf{0.044}$ & $\mathbf{0.497}\pm\mathbf{0.002}$ & \textbf{567} \\
\bottomrule
\end{tabular*}
\end{table*}

\subsection{Computational Efficiency}
\label{sec:inference_cost}

The detection gains on UCF-Crime and MSAD come with the lowest
processing time and FLOP count among the compared pipelines
(Table~\ref{tab:external_cost}).
DeCoVAD processes a video in 36.51 seconds on UCF-Crime and
10.22 seconds on MSAD on average, giving speedups of
$6.3\times$ and $12.2\times$ over PRISM.
Its total processing time is less than half the total video duration
on both timing sets.
The lower FLOP counts show that this reduction in elapsed time
is accompanied by lower computation on the same videos.

DeCoVAD keeps visual encoding, context processing, and anomaly scoring
within a single frozen VLM.
This avoids the additional model calls used for event segmentation,
text reasoning, and retrieval in modular
pipelines~\cite{zanella2024harnessing,li2026vadtree}.
Visual features are shared by the two prefix constructions, and
the resulting KV cache is reused across target questions.
Reading scores directly from answer probabilities also avoids
generating event descriptions.
These choices keep repeated computation limited while retaining
context for anomaly scoring.

All methods process the same six complete videos per dataset
on RTX PRO 6000 Blackwell GPUs, retaining their own backbones
and precision.
We select the 20th, 50th, and 80th percentile positions by duration
within each of the normal and anomalous groups, without using
detection scores.
The MSAD anomalous pool is the Protocol~(ii) test set.
Processing time includes decoding through score postprocessing,
with mean and standard deviation over three repetitions.
Time / duration divides total processing time by total video duration.
Supplementary Section~\ref{sec:timing_videos} lists the videos and
details the timing and FLOP measurements.

\begin{table}[t]
\centering
\caption{Ablation without temporal smoothing (\%).
16/16 counts scored-window/context frames.
For K/V, $\checkmark$ denotes Partitioned and -- denotes Full.
The last row is DeCoVAD.}
\label{tab:ucf_ablation}
\small
\setlength{\tabcolsep}{2pt}
\renewcommand{\arraystretch}{1.12}
\begin{tabular*}{\columnwidth}{@{\extracolsep{\fill}}cccrrrr@{}}
\toprule
\multirow{2}{*}{Sampling} & \multicolumn{2}{c}{Partitioned}
& \multicolumn{2}{c}{UCF-Crime} & \multicolumn{2}{c}{XD-Violence} \\
\cmidrule(lr){2-3}\cmidrule(lr){4-5}\cmidrule(l){6-7}
& K & V & AUROC & AP & AUROC & AP \\
\midrule
Uniform32 & -- & -- & 86.11 & 40.41 & 90.11 & 71.56 \\
16/16 & -- & -- & 87.12 & 42.60 & 90.52 & 72.66 \\
16/16 & $\checkmark$ & -- & 85.60 & 38.39 & 89.47 & 71.26 \\
16/16 & $\checkmark$ & $\checkmark$ & 87.76 & 42.82 & 90.75 & 72.58 \\
16/16 & -- & $\checkmark$ & \textbf{88.03} & \textbf{45.12} & \textbf{91.35} & \textbf{74.29} \\
\bottomrule
\end{tabular*}
\end{table}

\begin{figure*}[t]
\centering
\includegraphics[width=\textwidth]{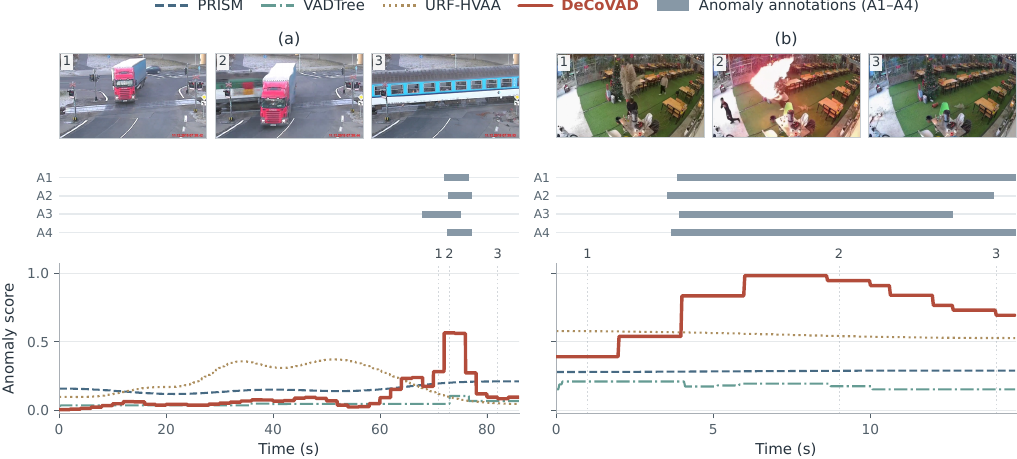}
\caption{
Qualitative comparison of (a) a collision in RoadAccidents127 from UCF-Crime and (b) a fire in Fire\_22 from MSAD.
Numbers on the top-row frames mark their locations on the anomaly score graphs.
Gray bars in A1--A4 show the four annotations for Prob-AUC.
}
\label{fig:qualitative}
\end{figure*}

\subsection{Ablation Study}
\label{sec:ablation}

Table~\ref{tab:ucf_ablation} examines the contributions of temporal
sampling and key-value construction.
All configurations use the same backbone, observation range,
and budget of 32 input frames.
We compare raw scores without the common temporal smoothing step.
Uniform32 samples the observation range uniformly.
The other configurations share the same input, with 16 frames from
the scored window and 16 from context when context is available.

\paragraph{Sparse context and dense scored window.}
Sparse context and a dense scored window improve detection over
uniform sampling.
For the Full Prefix, the 16/16 allocation raises UCF-Crime AUROC
from 86.11\% to 87.12\% and XD-Violence AP from 71.56\% to 72.66\%.
This allocation gives greater temporal detail to the scored window
while retaining a broader view through sparse context.
The gains support allocating frames according to the different
roles of the scored window and its surroundings.

\paragraph{Decoupled key-value construction.}
Full K with Partitioned V achieves the highest AUROC and AP among
the four K/V configurations on both datasets.
It improves UCF-Crime AUROC from the Full Prefix's 87.12\% to 88.03\%
and XD-Violence AP from 72.66\% to 74.29\%.
The Partitioned Prefix also improves UCF-Crime AUROC over the Full
Prefix, but scores below DeCoVAD on both datasets.
For example, its XD-Violence AP is 72.58\%, compared with 74.29\%
for DeCoVAD.
These results suggest that cross-group dependencies remain useful
for keys even as values benefit from separate construction.

The reverse combination, Partitioned K with Full V, lowers both
AUROC and AP below the Full and Partitioned Prefixes.
This contrast suggests that the benefit depends on which temporal
dependencies are retained in keys and values.
The results favor retaining cross-group dependencies for keys and
constructing values separately for the scored window and context group.

\subsection{Qualitative Results}
\label{sec:qualitative}

Figure~\ref{fig:qualitative} contrasts a brief collision with a
developing fire to show how the scores follow events of different
duration.
DeCoVAD produces a localized peak for the collision and a sustained
response to the fire, illustrating the within-video discrimination
measured in Table~\ref{tab:within_video}.

In RoadAccidents127 from UCF-Crime, DeCoVAD produces a distinct peak
around the collision and keeps scores low through most of the preceding
footage.
Its scores then fall while the train continues to pass through the scene.
URF-HVAA instead assigns its highest scores to earlier footage outside
all four annotated intervals.
PRISM and VADTree show smaller changes around the collision.
The four annotations differ in onset but all include the collision
near DeCoVAD's peak, placing its strongest response within their
shared event interval.

In Fire\_22 from MSAD, DeCoVAD's scores rise as the fire develops,
remain high during the visible flare, and decrease afterward.
The compared methods vary little over the same period and do not show
a corresponding rise during the fire.
The annotations agree on the active fire but differ on its aftermath.
DeCoVAD's scores decrease during this later period but remain above
their pre-event level.
Together, the examples show distinct responses to a brief event
and an ongoing event, alongside boundary differences represented
in the multiple-annotation evaluation in Table~\ref{tab:multiple_annotations}.

\section{Limitations}
\label{sec:limitations}

We study decoupled key-value construction for temporal anomaly scoring
in frozen autoregressive VLMs.
DeCoVAD uses surrounding frames as context when scoring a target
window, so the resulting score may depend on surrounding events.
In this design, the partition is determined by the scored window
and does not account for shot boundaries.
This design may be problematic for videos with scene changes.
For instance, in edited footage, temporally nearby frames may belong
to a different scene and provide context that is less relevant to
the target window.
This is a potential limitation for datasets containing edited videos,
such as XD-Violence~\cite{wu2020not}.
A possible extension is to select context based on scene continuity.

\section{Conclusion}
\label{sec:conclusion}

We presented DeCoVAD that constructs keys and values with different
temporal dependencies for training-free video anomaly detection.
Full K retains cross-group context for attention matching, while
Partitioned V is constructed separately for the scored window and its
context group.
DeCoVAD achieves the best detection and within-video ranking performance
among the compared methods on UCF-Crime and MSAD while reducing processing
time.
Its detection advantage also persists under multiple temporal annotations.
These results show that training-free VAD can benefit from changing how
a frozen VLM encodes temporal context, without auxiliary pretrained
models or additional parameter training.

\clearpage

\section{LLM Usage Statement}

We used ChatGPT and Codex (OpenAI) to refine author-written text, generate portions of the implementation code, and assist in refining experimental procedures and analyses. 
All AI-generated code was reviewed and revised by the authors. 
No generative AI tools were used for related work, figures, data creation or annotation, or the formulation of research ideas, hypotheses, claims, and conclusions. 
The authors verified the final manuscript and experimental results.

{
    \small
    \bibliographystyle{ieeenat_fullname}
    \bibliography{main}

@String(CVPR= {IEEE Conf. Comput. Vis. Pattern Recog.})

@String(ICCV= {Int. Conf. Comput. Vis.})

@String(ICIP = {IEEE Int. Conf. Image Process.})

@String(AAAI = {AAAI})

@String(CVPR  = {CVPR})

@String(ICCV  = {ICCV})

@String(ICIP  = {ICIP})

@inproceedings{sultani2018real,
  title={Real-world anomaly detection in surveillance videos},
  author={Sultani, Waqas and Chen, Chen and Shah, Mubarak},
  booktitle={2018 IEEE/CVF Conference on Computer Vision and Pattern Recognition},
  pages={6479--6488},
  year={2018},
  organization={IEEE}
}

@inproceedings{wu2024vadclip,
  title={Vadclip: Adapting vision-language models for weakly supervised video anomaly detection},
  author={Wu, Peng and Zhou, Xuerong and Pang, Guansong and Zhou, Lingru and Yan, Qingsen and Wang, Peng and Zhang, Yanning},
  booktitle={Proceedings of the AAAI conference on artificial intelligence},
  volume={38},
  number={6},
  pages={6074--6082},
  year={2024}
}

@inproceedings{liu2018future,
  title={Future frame prediction for anomaly detection--a new baseline},
  author={Liu, Wen and Luo, Weixin and Lian, Dongze and Gao, Shenghua},
  booktitle={Proceedings of the IEEE conference on computer vision and pattern recognition},
  pages={6536--6545},
  year={2018}
}

@inproceedings{wu2020not,
  title={Not only look, but also listen: Learning multimodal violence detection under weak supervision},
  author={Wu, Peng and Liu, Jing and Shi, Yujia and Sun, Yujia and Shao, Fangtao and Wu, Zhaoyang and Yang, Zhiwei},
  booktitle={European conference on computer vision},
  pages={322--339},
  year={2020},
  organization={Springer}
}

@article{zhu2024advancing,
  title={Advancing video anomaly detection: A concise review and a new dataset},
  author={Zhu, Liyun and Wang, Lei and Raj, Arjun and Gedeon, Tom and Chen, Chen},
  journal={Advances in Neural Information Processing Systems},
  volume={37},
  pages={89943--89977},
  year={2024}
}

@inproceedings{wang2019gods,
  title={Gods: Generalized one-class discriminative subspaces for anomaly detection},
  author={Wang, Jue and Cherian, Anoop},
  booktitle={2019 IEEE/CVF International Conference on Computer Vision (ICCV)},
  pages={8200--8210},
  year={2019},
  organization={IEEE}
}

@inproceedings{song2025anomaly,
  title={Anomaly detection for people with visual impairments using an egocentric 360-degree camera},
  author={Song, Inpyo and Lee, Sanghyeon and Joo, Minjun and Lee, Jangwon},
  booktitle={2025 IEEE/CVF Winter Conference on Applications of Computer Vision (WACV)},
  pages={2828--2837},
  year={2025},
  organization={IEEE}
}

@article{li2026vadtree,
  title={Vadtree: Explainable training-free video anomaly detection via hierarchical granularity-aware tree},
  author={Li, Wenlong and Xu, Yifei and Rao, Yuan and Wang, Zhenhua and Deng, Shuiguang},
  journal={Advances in Neural Information Processing Systems},
  volume={38},
  pages={148372--148404},
  year={2026}
}

@inproceedings{shao2025eventvad,
  title={Eventvad: Training-free event-aware video anomaly detection},
  author={Shao, Yihua and He, Haojin and Li, Sijie and Chen, Siyu and Long, Xinwei and Zeng, Fanhu and Fan, Yuxuan and Zhang, Muyang and Yan, Ziyang and Ma, Ao and others},
  booktitle={Proceedings of the 33rd ACM International Conference on Multimedia},
  pages={2586--2595},
  year={2025}
}

@article{lin2026unified,
  title={A unified reasoning framework for holistic zero-shot video anomaly analysis},
  author={Lin, Dongheng and Qu, Mengxue and Han, Kunyang and Jiao, Jianbo and Jin, Xiaojie and Wei, Yunchao},
  journal={Advances in Neural Information Processing Systems},
  volume={38},
  pages={29713--29744},
  year={2026}
}

@inproceedings{zanella2024harnessing,
  title={Harnessing large language models for training-free video anomaly detection},
  author={Zanella, Luca and Menapace, Willi and Mancini, Massimiliano and Wang, Yiming and Ricci, Elisa},
  booktitle={2024 IEEE/CVF Conference on Computer Vision and Pattern Recognition (CVPR)},
  pages={18527--18536},
  year={2024},
  organization={IEEE}
}

@inproceedings{liu2024improved,
  title={Improved baselines with visual instruction tuning},
  author={Liu, Haotian and Li, Chunyuan and Li, Yuheng and Lee, Yong Jae},
  booktitle={2024 IEEE/CVF Conference on Computer Vision and Pattern Recognition (CVPR)},
  pages={26286--26296},
  year={2024},
  organization={IEEE}
}

@inproceedings{radford2021learning,
  title={Learning transferable visual models from natural language supervision},
  author={Radford, Alec and Kim, Jong Wook and Hallacy, Chris and Ramesh, Aditya and Goh, Gabriel and Agarwal, Sandhini and Sastry, Girish and Askell, Amanda and Mishkin, Pamela and Clark, Jack and others},
  booktitle={International conference on machine learning},
  pages={8748--8763},
  year={2021},
  organization={PmLR}
}

@inproceedings{zhou2023dual,
  title={Dual memory units with uncertainty regulation for weakly supervised video anomaly detection},
  author={Zhou, Hang and Yu, Junqing and Yang, Wei},
  booktitle={Proceedings of the AAAI conference on artificial intelligence},
  volume={37},
  number={3},
  pages={3769--3777},
  year={2023}
}

@inproceedings{ye2025vera,
  title={Vera: Explainable video anomaly detection via verbalized learning of vision-language models},
  author={Ye, Muchao and Liu, Weiyang and He, Pan},
  booktitle={2025 IEEE/CVF Conference on Computer Vision and Pattern Recognition (CVPR)},
  pages={8679--8688},
  year={2025},
  organization={IEEE}
}

@inproceedings{tian2021weakly,
  title={Weakly-supervised video anomaly detection with robust temporal feature magnitude learning},
  author={Tian, Yu and Pang, Guansong and Chen, Yuanhong and Singh, Rajvinder and Verjans, Johan W and Carneiro, Gustavo},
  booktitle={2021 IEEE/CVF International Conference on Computer Vision (ICCV)},
  pages={4955--4966},
  year={2021},
  organization={IEEE}
}

@inproceedings{joo2023clip,
  title={Clip-tsa: Clip-assisted temporal self-attention for weakly-supervised video anomaly detection},
  author={Joo, Hyekang Kevin and Vo, Khoa and Yamazaki, Kashu and Le, Ngan},
  booktitle={2023 IEEE International Conference on Image Processing (ICIP)},
  pages={3230--3234},
  year={2023},
  organization={IEEE}
}

@inproceedings{wu2024weakly,
  title={Weakly supervised video anomaly detection and localization with spatio-temporal prompts},
  author={Wu, Peng and Zhou, Xuerong and Pang, Guansong and Yang, Zhiwei and Yan, Qingsen and Wang, Peng and Zhang, Yanning},
  booktitle={Proceedings of the 32nd ACM International Conference on Multimedia},
  pages={9301--9310},
  year={2024}
}

@inproceedings{zhang2025holmes,
  title={Holmes-vau: Towards long-term video anomaly understanding at any granularity},
  author={Zhang, Huaxin and Xu, Xiaohao and Wang, Xiang and Zuo, Jialong and Huang, Xiaonan and Gao, Changxin and Zhang, Shanjun and Yu, Li and Sang, Nong},
  booktitle={2025 IEEE/CVF Conference on Computer Vision and Pattern Recognition (CVPR)},
  pages={13843--13853},
  year={2025},
  organization={IEEE}
}

@article{song2026vlm,
  title={A VLM Answer Is Not an Anomaly Score: Rank Compression Across Image and Video Anomaly Detection},
  author={Song, Inpyo and Lee, Jangwon},
  journal={arXiv preprint arXiv:2608.21244},
  year={2026}
}

@article{bai2025qwen3,
  title={Qwen3-vl technical report},
  author={Bai, Shuai and Cai, Yuxuan and Chen, Ruizhe and Chen, Keqin and Chen, Xionghui and Cheng, Zesen and Deng, Lianghao and Ding, Wei and Gao, Chang and Ge, Chunjiang and others},
  journal={arXiv preprint arXiv:2511.21631},
  year={2025}
}

@inproceedings{chenprism,
  title={PRISM: Training-Free Video Anomaly Detection via Intrinsic Statistical Modeling},
  author={Chen, Yuantong and Ding, Zhengyan and Shang, YanFeng},
  booktitle={Forty-third International Conference on Machine Learning}
}

@article{song2026look,
  title={Look Inside Each Video: Rethinking How Video Anomaly Detection Is Evaluated},
  author={Song, Inpyo and Lee, Jangwon},
  journal={arXiv preprint arXiv:2608.21854},
  year={2026}
}

@article{liu2025rethinking,
  title={Rethinking metrics and benchmarks of video anomaly detection},
  author={Liu, Zihao and Wu, Xiaoyu and Li, Wenna and Yang, Linlin and Wang, Shengjin},
  journal={arXiv preprint arXiv:2505.19022},
  year={2025}
}

@inproceedings{lim2026corevad,
  title={CoReVAD: A Contextual Reasoning Framework for Training-Free Video Anomaly Detection},
  author={Lim, Hyeongmuk and Hur, Youngbum},
  booktitle={International Conference on Pattern Recognition},
  pages={418--432},
  year={2026},
  organization={Springer}
}

@article{chen2023january,
  title={January 7-14). Mgfn: Magnitude-contrastive glance-and-focus network for weakly supervised video anomaly detection. Proceedings of the AAAI Conference on Artificial Intelligence, Washington, DC, USA},
  author={Chen, Y and Liu, Z and Zhang, B and Fok, W and Qi, X and Wu, YC},
  year={2023}
}

@inproceedings{yang2025ape,
  title={Ape: Faster and longer context-augmented generation via adaptive parallel encoding},
  author={Yang, Xinyu and Chen, Tianqi and Chen, Beidi},
  booktitle={International Conference on Learning Representations},
  volume={2025},
  pages={82887--82907},
  year={2025}
}

@inproceedings{10.1145/3689031.3696098,
title = {CacheBlend: Fast Large Language Model Serving for RAG with Cached Knowledge Fusion},
author = {Yao, Jiayi and Li, Hanchen and Liu, Yuhan and Ray, Siddhant and Cheng, Yihua and Zhang, Qizheng and Du, Kuntai and Lu, Shan and Jiang, Junchen},
booktitle = {Proceedings of the Twentieth European Conference on Computer Systems},
year = {2025},
pages = {94–109},
}

@inproceedings{song2025real,
  title={Real-time traffic accident anticipation with feature reuse},
  author={Song, Inpyo and Lee, Jangwon},
  booktitle={2025 IEEE International Conference on Image Processing (ICIP)},
  pages={2312--2317},
  year={2025},
  organization={IEEE}
}

@article{song2026instance,
  title={Instance-aligned captions for explainable video anomaly detection},
  author={Song, Inpyo and Joo, Minjun and Kwon, Joonhyung and Jeon, Eunji and Lee, Jangwon},
  journal={arXiv preprint arXiv:2601.08155},
  year={2026}
}

@inproceedings{song2026bounding,
  title={Bounding-box trajectories matter for video anomaly detection},
  author={Song, Inpyo and Lee, Jangwon},
  booktitle={European Conference on Computer Vision},
  pages={175--193},
  year={2026},
  organization={Springer}
}

@article{song2026rethinking,
  title={Rethinking Open-World Video Anomaly Detection: Diagnosing Definition Blindness},
  author={Song, Inpyo and Lee, Jangwon},
  journal={arXiv preprint arXiv:2607.20780},
  year={2026}
}

@inproceedings{hasan2016learning,
  title={Learning temporal regularity in video sequences},
  author={Hasan, Mahmudul and Choi, Jonghyun and Neumann, Jan and Roy-Chowdhury, Amit K and Davis, Larry S},
  booktitle={Proceedings of the IEEE conference on computer vision and pattern recognition},
  pages={733--742},
  year={2016}
}

@inproceedings{park2020learning,
  title={Learning memory-guided normality for anomaly detection},
  author={Park, Hyunjong and Noh, Jongyoun and Ham, Bumsub},
  booktitle={2020 IEEE/CVF Conference on Computer Vision and Pattern Recognition (CVPR)},
  pages={14360--14369},
  year={2020},
  organization={IEEE}
}

@inproceedings{zhong2019graph,
  title={Graph convolutional label noise cleaner: Train a plug-and-play action classifier for anomaly detection},
  author={Zhong, Jia-Xing and Li, Nannan and Kong, Weijie and Liu, Shan and Li, Thomas H and Li, Ge},
  booktitle={2019 IEEE/CVF conference on computer vision and pattern recognition (CVPR)},
  pages={1237--1246},
  year={2019},
  organization={IEEE}
}

@article{vaswani2017attention,
  title={Attention is all you need},
  author={Vaswani, Ashish and Shazeer, Noam and Parmar, Niki and Uszkoreit, Jakob and Jones, Llion and Gomez, Aidan N and Kaiser, {\L}ukasz and Polosukhin, Illia},
  journal={Advances in neural information processing systems},
  volume={30},
  year={2017}
}

@inproceedings{feichtenhofer2019slowfast,
  title={Slowfast networks for video recognition},
  author={Feichtenhofer, Christoph and Fan, Haoqi and Malik, Jitendra and He, Kaiming},
  booktitle={2019 IEEE/CVF international conference on computer vision (ICCV)},
  pages={6201--6210},
  year={2019},
  organization={IEEE}
}

@inproceedings{wang2018non,
  title={Non-local neural networks},
  author={Wang, Xiaolong and Girshick, Ross and Gupta, Abhinav and He, Kaiming},
  booktitle={2018 IEEE/CVF conference on computer vision and pattern recognition},
  pages={7794--7803},
  year={2018},
  organization={IEEE}
}

@article{bertasius2021spacetime,
  title={Is space-time attention all you need for video understanding?},
  author={Bertasius, Gedas and Wang, Heng and Torresani, Lorenzo},
  journal={arXiv preprint arXiv:2102.05095},
  year={2021}
}

@inproceedings{kwon2023efficient,
  title={Efficient memory management for large language model serving with pagedattention},
  author={Kwon, Woosuk and Li, Zhuohan and Zhuang, Siyuan and Sheng, Ying and Zheng, Lianmin and Yu, Cody Hao and Gonzalez, Joseph and Zhang, Hao and Stoica, Ion},
  booktitle={Proceedings of the 29th symposium on operating systems principles},
  pages={611--626},
  year={2023}
}

@article{gim2024promptcache,
  title={Prompt cache: Modular attention reuse for low-latency inference},
  author={Gim, In and Chen, Guojun and Lee, Seung-seob and Sarda, Nikhil and Khandelwal, Anurag and Zhong, Lin},
  journal={Proceedings of Machine Learning and Systems},
  volume={6},
  pages={325--338},
  year={2024}
}

@inproceedings{zhang2023completeness,
  title={Exploiting completeness and uncertainty of pseudo labels for weakly supervised video anomaly detection},
  author={Zhang, Chen and Li, Guorong and Qi, Yuankai and Wang, Shuhui and Qing, Laiyun and Huang, Qingming and Yang, Ming-Hsuan},
  booktitle={2023 IEEE/CVF Conference on Computer Vision and Pattern Recognition (CVPR)},
  pages={16271--16280},
  year={2023},
  organization={IEEE}
}

@inproceedings{wu2024openvocabulary,
  title={Open-vocabulary video anomaly detection},
  author={Wu, Peng and Zhou, Xuerong and Pang, Guansong and Sun, Yujia and Liu, Jing and Wang, Peng and Zhang, Yanning},
  booktitle={2024 IEEE/CVF Conference on Computer Vision and Pattern Recognition (CVPR)},
  pages={18297--18307},
  year={2024},
  organization={IEEE}
}

@inproceedings{li2025anomize,
  title={Anomize: Better open vocabulary video anomaly detection},
  author={Li, Fei and Liu, Wenxuan and Chen, Jingjing and Zhang, Ruixu and Wang, Yuran and Zhong, Xian and Wang, Zheng},
  booktitle={2025 IEEE/CVF Conference on Computer Vision and Pattern Recognition (CVPR)},
  pages={29203--29212},
  year={2025},
  organization={IEEE}
}

@inproceedings{wang2022jigsaw,
  title={Video anomaly detection by solving decoupled spatio-temporal jigsaw puzzles},
  author={Wang, Guodong and Wang, Yunhong and Qin, Jie and Zhang, Dongming and Bao, Xiuguo and Huang, Di},
  booktitle={European Conference on Computer Vision},
  pages={494--511},
  year={2022},
  organization={Springer}
}

@inproceedings{yang2025follow,
  title={Follow the rules: reasoning for video anomaly detection with large language models},
  author={Yang, Yuchen and Lee, Kwonjoon and Dariush, Behzad and Cao, Yinzhi and Lo, Shao-Yuan},
  booktitle={European Conference on Computer Vision},
  pages={304--322},
  year={2024},
  organization={Springer}
}

@inproceedings{xu2025kv,
title={{KV} Shifting Attention Enhances Language Modeling},
author={Mingyu Xu and Bingning Wang and Weipeng Chen},
booktitle={Forty-second International Conference on Machine Learning},
year={2025}
}

@inproceedings{zhou2025value,
  title={Value residual learning},
  author={Zhou, Zhanchao and Wu, Tianyi and Jiang, Zhiyun and Obeid, Fares and Lan, Zhenzhong},
  booktitle={Proceedings of the 63rd Annual Meeting of the Association for Computational Linguistics (Volume 1: Long Papers)},
  pages={28341--28356},
  year={2025}
}

@article{zhu2025internvl3,
  title={Internvl3: Exploring advanced training and test-time recipes for open-source multimodal models},
  author={Zhu, Jinguo and Wang, Weiyun and Chen, Zhe and Liu, Zhaoyang and Ye, Shenglong and Gu, Lixin and Tian, Hao and Duan, Yuchen and Su, Weijie and Shao, Jie and others},
  journal={arXiv preprint arXiv:2504.10479},
  year={2025}
}
}

\clearpage

\clearpage
\setcounter{page}{1}
\maketitlesupplementary

\section{Inference Setup}
\label{sec:scoring_prompt}

\paragraph{Video input and prompt.}
DeCoVAD scores an eight-second window every four seconds. For each window,
we sample 32 RGB frames from an observation of up to 32 seconds centered
on the window. We take 16 frames at uniform intervals within the scored
window and split the other 16 equally between earlier and later context.
When only one side is available, all 16 context frames come from that
side. If the video fits within one scored window, we sample all 32 frames
from that window.
We resize the frames to $448\times448$ pixels and present them in
chronological order. Qwen3-VL assigns each consecutive frame pair its
mean timestamp. InternVL3-8B receives one image per frame with its
individual timestamp.

We ask a separate question about each half of the scored window using
the same frames. The prompt below is shared across datasets and backbones.
The phrase ``video start'' refers to the start of the observation.
The placeholders \texttt{<start>} and \texttt{<end>} give the target
boundaries in seconds from that point, to three decimal places.
\begin{quote}
\small
An anomalous event is an unusual harmful action or an ongoing dangerous state.
Ordinary walking, shopping, gathering, and normal traffic are not anomalous events.
Count a continuing event, such as an active fire, even without a new action.
Evidence that an event happened earlier is not sufficient by itself.
\newline
The timestamps are seconds relative to the video start.
TARGET is from \texttt{<start>} seconds inclusive to \texttt{<end>} seconds exclusive.
Judge only TARGET.
Frames outside TARGET are context; an event visible only there does not count.
Does an anomalous event visibly occur in TARGET?
Answer only Yes or No.
\end{quote}

\paragraph{Anomaly score.}
For both Qwen3-VL-8B and InternVL3-8B, we compute the anomaly score
directly from the unscaled next-token logits for Yes and No
(Eq.~\ref{eq:interval_score}). This readout requires no token generation,
so sampling temperature and maximum output length do not apply.

\section{Further Experiments}
\label{sec:further_experiments}

\subsection{Transfer to InternVL3-8B}
\label{sec:internvl_transfer}

We repeat the prefix comparison with a frozen InternVL3-8B
backbone~\cite{zhu2025internvl3}.
The Full Prefix, Partitioned Prefix, and DeCoVAD use the same sampled
frames and target questions. Uniform32 provides a reference with uniform
sampling over the observation.

\begin{table}[!tbp]
\centering
\caption{Frame-level detection with InternVL3-8B (\%).}
\label{tab:internvl_transfer}
\small
\setlength{\tabcolsep}{1.6pt}
\begin{tabular*}{\columnwidth}{@{\extracolsep{\fill}}lrrrrrr@{}}
\toprule
& \multicolumn{2}{c}{UCF-Crime} & \multicolumn{2}{c}{XD-Violence}
& \multicolumn{2}{c}{MSAD} \\
\cmidrule(lr){2-3}\cmidrule(lr){4-5}\cmidrule(l){6-7}
Configuration & AUROC & AP & AUROC & AP & AUROC & AP \\
\midrule
Uniform32 & 83.26 & 35.98 & 89.29 & 73.66 & 87.24 & 76.56 \\
Full Prefix & 83.52 & 37.91 & 89.57 & 73.85 & 87.64 & 76.81 \\
Partitioned Prefix & 83.17 & 35.82 & 90.47 & 75.92 & 87.94 & 78.36 \\
DeCoVAD & \textbf{85.96} & \textbf{40.15} & \textbf{91.73}
& \textbf{78.26} & \textbf{88.88} & \textbf{79.35} \\
\bottomrule
\end{tabular*}
\end{table}

DeCoVAD achieves the highest AUROC and AP among the four configurations
on all three datasets (Table~\ref{tab:internvl_transfer}).
The comparison with the Partitioned Prefix isolates the choice of keys.
Both use Partitioned V, but DeCoVAD takes its keys from the Full Prefix.
This change raises UCF-Crime AUROC from 83.17\% to 85.96\% and
XD-Violence AP from 75.92\% to 78.26\%.

\subsection{Value-Norm Restoration}
\label{sec:norm_restoration}

DeCoVAD combines Full K with the original Partitioned V.
We additionally test whether matching the value scale of the Full
Prefix improves detection.
For a fixed scored window, layer, and KV head, let $V_{F,i}$ and
$V_{P,i}$ be the Full and Partitioned Prefix value vectors at token
position $i$.
For $V_{P,i}\ne\mathbf{0}$, the restored value $\widetilde{V}_{P,i}$ is
\begin{equation}
\widetilde{V}_{P,i}=V_{P,i}
\frac{\lVert V_{F,i}\rVert_2}{\lVert V_{P,i}\rVert_2}.
\label{eq:supp_norm_restoration}
\end{equation}
Here, $\lVert\cdot\rVert_2$ is the Euclidean norm.
The keys remain $K_{F,i}$.
This changes only the magnitude of each transferred value while
preserving its direction.

Table~\ref{tab:norm_restoration} compares both configurations on all
three datasets with the same inputs and questions.
Restoration increases smoothed AUROC by 0.05 percentage points on
UCF-Crime and 0.20 points on MSAD, with a change below 0.01 points
on XD-Violence.
Its effect on AP differs across datasets.
UCF-Crime AP decreases by 0.39 points, while MSAD and XD-Violence AP
increase by 0.43 and 0.11 points, respectively.
The main method uses Full K and Partitioned V directly.

\begin{table}[!tbp]
\centering
\caption{Value-norm restoration (\%).}
\label{tab:norm_restoration}
\small
\setlength{\tabcolsep}{2pt}
\renewcommand{\arraystretch}{1.08}
\begin{tabular*}{\columnwidth}{@{\extracolsep{\fill}}lrrrr@{}}
\toprule
\multirow{2}{*}{Configuration}
& \multicolumn{2}{c}{AUROC} & \multicolumn{2}{c}{AP} \\
\cmidrule(lr){2-3}\cmidrule(l){4-5}
& Raw & Smoothed & Raw & Smoothed \\
\midrule
\multicolumn{5}{@{}l}{\textit{UCF-Crime}} \\
DeCoVAD & 88.03 & 88.30 & 45.12 & 46.15 \\
+ norm restoration & 88.06 & 88.35 & 44.89 & 45.76 \\
\midrule
\multicolumn{5}{@{}l}{\textit{MSAD}} \\
DeCoVAD & 89.88 & 90.15 & 81.89 & 82.40 \\
+ norm restoration & 90.09 & 90.36 & 82.30 & 82.83 \\
\midrule
\multicolumn{5}{@{}l}{\textit{XD-Violence}} \\
DeCoVAD & 91.35 & 91.59 & 74.29 & 75.64 \\
+ norm restoration & 91.35 & 91.60 & 74.40 & 75.75 \\
\bottomrule
\end{tabular*}
\end{table}

\section{Computational Cost and Video Selection}
\label{sec:timing_videos}

DeCoVAD uses the same configuration for detection and timing.
Temporal smoothing uses $\delta=2$ seconds and weights $(1/4,1/2,1/4)$ at offsets
$(-\delta,0,+\delta)$ on all three datasets.
We linearly interpolate scores between frame timestamps and use
the endpoint scores outside the video range.

Processing time covers decoding, sampling, inference, frame-score
aggregation, and postprocessing.
Model loading, warmup, and output writing are excluded.
For each of three repetitions, we compute the mean processing time
per video and the ratio of total processing time to total video duration.
Table~\ref{tab:external_cost} reports the mean and standard deviation
of each quantity across repetitions.

FLOPs are counted in one complete pass per video and averaged over
the same six videos per dataset.
Methods retain their original generation settings.
We count matrix multiplications, convolutions, and attention,
with two operations per multiply-add.
Attention counts include all query and key pairs for every method.
Elementwise operations and normalization are excluded.
One TFLOP denotes $10^{12}$ floating-point operations.

The timing set covers shorter, median, and longer videos within
the normal and anomalous groups of each dataset.
We sort each group by source video duration and select the 20th,
50th, and 80th percentile positions, rounding indices down.
The UCF-Crime pool is the test set.
For MSAD, the normal pool is shared by Protocols~(i) and~(ii),
and the anomalous pool comes from Protocol~(ii).
Selection does not use detection scores.
Each method is timed on the same complete videos within a dataset,
without temporal truncation.
Table~\ref{tab:timing_videos} lists the selected videos.

\begin{table}[!tbp]
\centering
\caption{Videos used for processing-time measurements.
Target percentiles are defined within each selection pool.}
\label{tab:timing_videos}
\small
\setlength{\tabcolsep}{3pt}
\renewcommand{\arraystretch}{1.08}
\begin{tabular}{@{}lrr@{}}
\toprule
Video & \shortstack{Target\\percentile} & Duration (s) \\
\midrule
\multicolumn{3}{@{}l}{\textit{UCF-Crime, normal}} \\
\texttt{Normal\_Videos\_289} & 20 & 28.8 \\
\texttt{Normal\_Videos\_882} & 50 & 55.1 \\
\texttt{Normal\_Videos\_439} & 80 & 140.9 \\
\midrule
\multicolumn{3}{@{}l}{\textit{UCF-Crime, anomalous}} \\
\texttt{Vandalism007} & 20 & 38.2 \\
\texttt{Shooting028} & 50 & 63.3 \\
\texttt{Shoplifting001} & 80 & 144.8 \\
\midrule
\multicolumn{3}{@{}l}{\textit{MSAD, normal}} \\
\texttt{MSAD\_normal\_testing\_119} & 20 & 24.9 \\
\texttt{MSAD\_normal\_testing\_11} & 50 & 25.0 \\
\texttt{MSAD\_normal\_testing\_35} & 80 & 30.0 \\
\midrule
\multicolumn{3}{@{}l}{\textit{MSAD, anomalous (Protocol~(ii))}} \\
\texttt{People\_falling\_38} & 20 & 8.4 \\
\texttt{Object\_falling\_7} & 50 & 13.1 \\
\texttt{Vandalism\_4} & 80 & 21.8 \\
\bottomrule
\end{tabular}
\end{table}

\end{document}